\documentclass[letterpaper]{article}
\usepackage{aaai2027}
\usepackage[hyphens]{url}
\usepackage{graphicx}
\usepackage{natbib}
\usepackage{caption}
\usepackage{booktabs}
\usepackage{multirow}
\usepackage{microtype}
\usepackage{array}
\usepackage{makecell}
\usepackage{amsmath}
\usepackage{amssymb}

\usepackage{enumitem}
\usepackage{listings}
\lstdefinestyle{prompt}{
  aboveskip=0pt,belowskip=0pt,tabsize=2,
  basicstyle=\ttfamily\footnotesize,
  breaklines=true,
  breakatwhitespace=true,
  breakautoindent=false,
  breakindent=0pt,
  columns=fullflexible,
  keepspaces=true,
  showstringspaces=false,
  frame=single,
  framerule=0.3pt,
  xleftmargin=0pt,
  xrightmargin=0pt,
}

\title{Enhancing 3D Medical MLLM via Reverse Chain-of-Thought Reasoning}
\author{
    Weiwei Cao\textsuperscript{\rm 1,2}\equalcontrib,
    Jianqin Liu\textsuperscript{\rm 1,2}\equalcontrib,
    Shiyuan Ma\textsuperscript{\rm 1,3}\equalcontrib,
    Wanxing Chang\textsuperscript{\rm 1,2},\\
    Ruifeng Yuan\textsuperscript{\rm 1,2},
    Bowen Shi\textsuperscript{\rm 1,2},
    Ling Zhang\textsuperscript{\rm 1,2},
    Jianpeng Zhang\textsuperscript{\rm 1,2}\corresponding
}
\affiliations{
    \textsuperscript{\rm 1}DAMO Academy, Alibaba Group\quad
    \textsuperscript{\rm 2}Hupan Lab\quad
    \textsuperscript{\rm 3}Xiamen University \\
    jianpeng.zhang0@gmail.com
}

\begin{document}

\maketitle

\begin{abstract}
Reasoning multimodal large language models (MLLMs) excel in general domains, but extending this success to 3D medical imaging remains challenging. Most existing medical MLLMs typically following a forward reasoning paradigm that progresses from image observations to sign detection and finally to disease identification. However, in 3D medical images where diagnostic-related signals are sparse and subtle, sign detection is often as difficult as recognizing disease semantics itself, forward reasoning yields only modest gains in diagnostic accuracy. This is further aggravated by 2D slice input-based medical MLLMs with inherently limited volumetric understanding. In this paper, we present MORSE, a knowledge-guided and hypothesis-driven reverse reasoning MLLM for 3D medical imaging that generates verifiable pathways and improves diagnostic performance. To provide the essential visual and linguistic grounding for reverse reasoning over 3D medical images, we first train a diagnosis-aware 3D vision tokenizer via organ-level contrastive learning to capture volumetric semantics. We then align this tokenizer with a general-purpose LLM through a lightweight transformer, using a curriculum of four increasingly complex VQA tasks to inject diagnostic capability. Finally, we ignite reverse reasoning: starting from potential diseases, the model queries the medical knowledge graph for corresponding signs and verifies their presence in the image space, transforming diagnosis into a hypothesis-verification process. 
MORSE outperforms competing MLLMs on EmergeCT, an internal dataset of patients with acute abdominal pain, and generalizes well to the public Merlin dataset, achieving the highest average AUC across 19 acute abdominal diseases on both datasets.
\end{abstract}


\section{Introduction}
Multimodal large language models (MLLMs) have demonstrated remarkable capabilities in general-domain vision-language tasks~\cite{guo2025deepseek, bai2025qwen2, chen2024internvl, hu2024bliva, wu2024next, yin2024survey, wu2023multimodal, zhang2024mm}, exhibiting sophisticated reasoning through the integration of visual and textual information~\cite{team2025kimi, team2025qwq, shen2025vlm, huang2025vision, luo2025gui, zhou2025reinforced, yao2024mulberry}. In healthcare, such models hold immense promise for unifying diverse clinical data, including medical images, radiology reports, electronic health records, and domain-specific knowledge, to assist clinicians in diagnostic decision-making with interpretable reasoning pathways ~\cite{li2023llava, sellergren2025medgemma, ye2025multimodal, dong2025generative, wang2025survey, shool2025systematic}. However, the translation of these advances to 3D medical imaging contexts faces significant challenges.

\begin{figure}[t]
    \centering
    \includegraphics[width=1.0\linewidth]{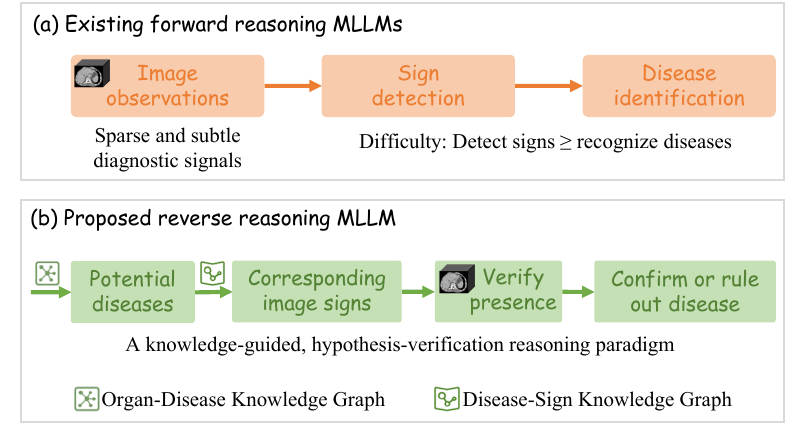}
    \caption{(a) Current MLLMs typically follow a \noindent\textbf{\textit{forward reasoning}} pipeline, where sign detection is often as challenging as disease recognition due to sparse and subtle diagnostic-related signals in 3D medical images. (b) Our proposed \noindent\textbf{\textit{reverse reasoning}} MLLM, following a knowledge-guided, hypothesis-verification reasoning paradigm, which starts with potential diseases, queries medical knowledge graphs for corresponding image signs, and verifies their presence in the image space to confirm or rule out candidate disease. Here, $\geq$ means “at least as difficult as”.}
    \label{fig:idea.}
\end{figure}

A critical limitation lies in the prevailing \noindent\textbf{\textit{Forward Reasoning}} paradigm adopted by most medical MLLMs~\cite{fan2025chestx, xu2025lingshu}: they reason from image observations to sign detection and finally to disease identification (Fig.~\ref{fig:idea.}a). While intuitive, this approach provides modest gains in 3D medical imaging, where diagnostic signals are sparse and subtle~\cite{cao2025boosting}. Locating relevant signs during reasoning is therefore at least as challenging as, and often more challenging than, directly recognizing disease semantics, rendering forward reasoning incapable of delivering meaningful gains. This limitation is further exacerbated by the fact that most existing medical MLLMs process 3D volumes as sequences of 2D slices~\cite{lai2025med, pan2025medvlm, jiang2025hulu, li2023llava, sellergren2025medgemma} to leverage pre-trained 2D general MLLMs, further discarding valuable spatial context and limiting volumetric understanding.

To address these challenges, we propose MORSE, a 3D \noindent\textbf{M}edical MLLM centered on hyp\noindent\textbf{O}thesis-driven \noindent\textbf{R}everse rea\noindent\textbf{S}oning with clinical \noindent\textbf{E}xpertise. Our model starts with potential diseases, queries the medical knowledge graph for corresponding imaging signs, and verifies their presence in the image space to confirm or rule out disease. We denote it as \noindent\textbf{\textit{Reverse Reasoning}} (Fig.~\ref{fig:idea.}b). 
Two auxiliary mechanisms are introduced solely to strengthen this reverse reasoning process. First, we employ an expert anomaly detector as an external tool that MORSE actively invokes to localize abnormal organs, producing focused diagnostic hypotheses that make reverse reasoning more efficient. Second, mirroring clinical practice, a lightweight but learnable review stage distills knowledge from radiology reports to re-examine MLLM-derived visual representations and reconsider all extra clinically possible diseases. 
This knowledge-guided, hypothesis-verification paradigm yields auditable pathways that explain why one disease is confirmed while others are ruled out, effectively improving diagnostic accuracy.

To enable effective reverse reasoning over 3D medical images, we first establish a perceptual foundation through progressive vision–language alignment. We train a diagnosis-aware 3D vision tokenizer via organ-level contrastive learning to encode rich volumetric semantics into visual tokens. We then bridge this tokenizer with a general-purpose LLM using a lightweight transformer and a curriculum of four increasingly complex VQA tasks, gradually injecting necessary diagnostic capability. These components collectively provide the essential visual and linguistic grounding for reverse reasoning on 3D medical images.

MORSE demonstrates superior performance on the internal acute abdominal pain dataset EmergeCT and exhibits robust generalization to the public Merlin dataset~\cite{blankemeier2024merlin} across four VQA tasks and 19 acute abdominal diseases. Specifically, MORSE achieves state-of-the-art results with an average VQA accuracy of 71.1\% and 56.9\% and disease-specific AUC of 85.6\% and 81.4\%, substantially outperforming existing baselines.
Our contributions are threefold:
(1) We propose reverse chain-of-thought reasoning, which inverts the typical forward reasoning pipeline by generating knowledge-guided hypotheses to drive disease diagnosis; (2) We develop a vision-language perceptual foundation that enables effective reverse reasoning over volumetric data, including a diagnosis-aware 3D vision tokenizer and a staged VQA alignment strategy; (3) We demonstrate superior diagnostic accuracy in collected EmergeCT and public Merlin datasets, validating reverse reasoning as a viable path toward clinically applicable 3D medical MLLMs.

\section{Related Work}
\subsection{Medical Multimodal Large Language Models}
While MLLMs~\cite{guo2025deepseek, team2025kimi, team2025qwq} have achieved remarkable success in general vision-language tasks~\cite{chen2024internvl, bai2025qwen2}, their extension to 3D medical imaging is still in a nascent stage. Most existing medical MLLMs~\cite{li2023llava, sellergren2025medgemma, pan2025medvlm, xu2025lingshu} predominantly operate on 2D slice sequences. This design choice is primarily motivated by the desire to leverage the powerful representation priors of pre-trained general-domain MLLMs. However, such 2D-centric approaches inherently discard critical volumetric context, thereby capping the model's diagnostic ceiling in complex 3D scenarios. 
Although a few pioneering works~\cite{wu2025towards, bai2024m3d, gai20253d} have begun to explore direct 3D volumetric inputs, effectively bridging 3D visual semantics with LLM reasoning remains an open challenge. In this work, to achieve a deeper understanding of 3D medical volumes and enhance diagnostic synthesis, we first pre-train a diagnosis-aware 3D vision tokenizer. By integrating this tokenizer with a general-purpose LLM via a lightweight transformer-based projector, we facilitate the injection of domain-specific diagnostic knowledge. This architecture ensures that disease understanding is grounded at the visual source, providing a robust perceptual foundation for subsequent complex reasoning tasks.

\subsection{Reasoning in Medical MLLMs}
Recent advances, notably catalyzed by DeepSeek-R1’s success~\cite{guo2025deepseek}, have popularized Group Relative Policy Optimization (GRPO)~\cite{shao2024deepseekmath} for medical reasoning, as seen in models like MedVLM-R1~\cite{pan2025medvlm} and MedR1~\cite{lai2025med}. These approaches fine-tune general MLLMs with rule-base rewards (i.e., format and accuracy) to generate more thoughtful responses; however, their reasoning capacity is largely inherited from base models not designed for 3D medical imaging, limiting their reasoning ability. Complementarily, some other works construct Chain-of-Thought (CoT) data via distillation from large language models such as GPT-4 and Gemini~\cite{xu2025lingshu, jiang2025hulu}, automated search~\cite{sun2025chiron}, or clinical workflow simulation~\cite{fan2025chestx}, enabling cold-start initialization followed by reinforcement learning to teach task-specific reasoning. Yet all these methods uniformly adopt a forward reasoning paradigm, starting from image observations to sign detection and finally to disease identification, which falters in 3D medical image scenarios where diagnostic signs are sparse and subtle. Locating relevant signs is often as difficult as recognizing diseases directly, thus forward reasoning brings limited gains in diagnostic accuracy. In contrast, we propose reverse reasoning, a prior hypothesis-driven paradigm that reduces reasoning complexity and yields higher diagnosis accuracy.

\section{Method}
\begin{figure*}
    \centering
    \includegraphics[width=1.0\linewidth]{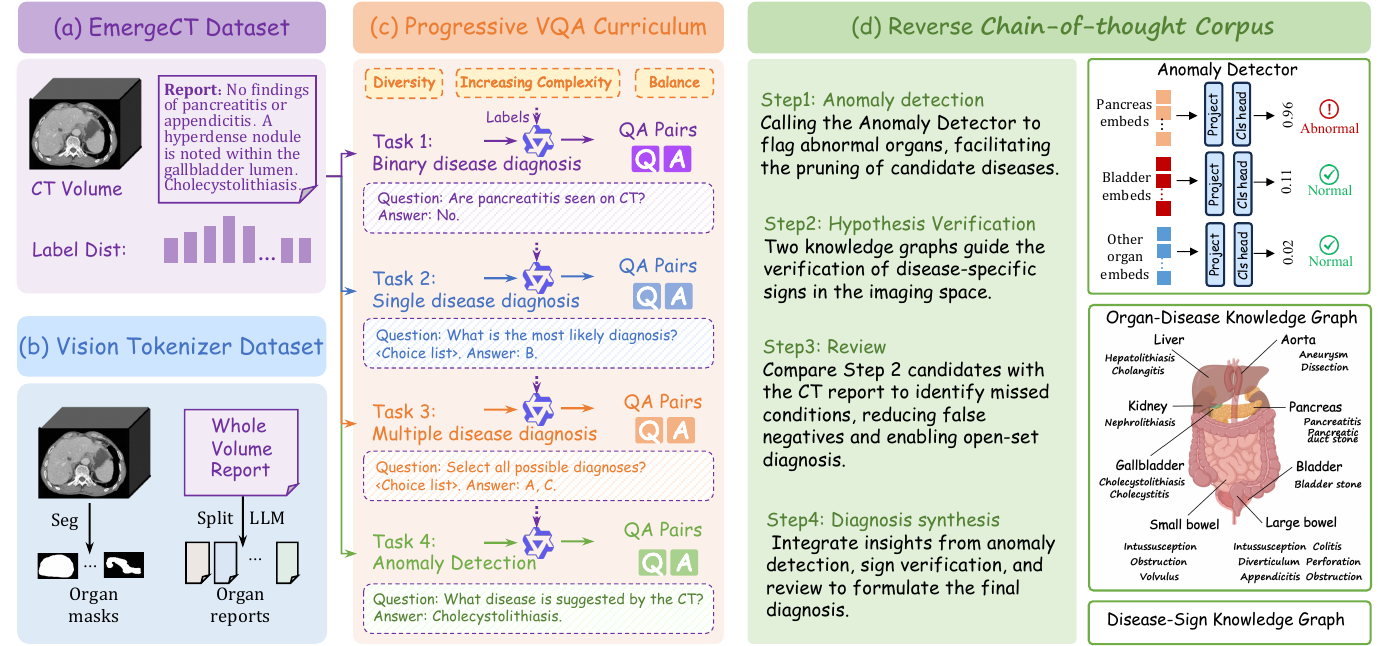}
    \caption{Overview of the data curation workflow. (a) The collected EmergeCT dataset (paired image-reports with disease labels) is utilized for model training, while the public Merlin dataset serves as an external generalization benchmark. (b) We derive a Vision Tokenizer Dataset from EmergeCT by generating organ-wise masks and reports. (c) A Progressive VQA Curriculum consisting of four tasks of increasing diagnostic complexity with explicit diversity and class balance. (d) The Reverse Chain-of-Thought corpus is generated via a four-step knowledge-guided, hypothesis-driven pipeline, leveraging an expert anomaly detector and dual knowledge graphs to ensure logical consistency and clinical relevance.}
    \label{fig:data_curation}
\end{figure*}
\subsection{Data Curation}
This section outlines our data curation pipeline. We first present EmergeCT, our collected emergency abdominal CT dataset, and then derive three specialized datasets: a Vision Tokenizer Dataset, a Progressive VQA Curriculum for diagnostic capability injection, and a Reverse CoT Reasoning Corpus to ignite reverse reasoning. An overview of the workflow is shown in Fig~\ref{fig:data_curation}.

\noindent\textbf{EmergeCT:} Our collected dataset comprises 30,827 emergency abdominal CT scans with radiology reports from a tertiary hospital. We split it at patient level into 23,827 train, 2,000 validation, and 5,000 test cases. The 19 diseases of 8 organs were selected for evaluation based on their prevalence in the dataset. Labels for each disease are initially derived via a LLM, validated by two radiologists. Merlin is reserved for external evaluation ({see Supp.~B for disease inclusion criteria and distribution}).

\noindent\textbf{Vision Tokenizer Dataset:} Following prior works~\cite{shui2025large,cao2025boosting}, we use TotalSegmentator~\cite{wasserthal2023totalsegmentator} to generate segmentation masks for candidate organs. To complement this visual decomposition, we employ a LLM to parse radiology reports into organ-specific descriptions, yielding paired visual–textual data for organ-level contrastive learning.

\noindent\textbf{Progressive VQA Curriculum:} We construct a progressive VQA curriculum with four tasks of increasing diagnostic complexity: binary judgment of disease presence, single disease identification from the candidate disease list, multiple diseases diagnosis of coexisting conditions, and open-ended anomaly detection without predefined options. Our data construction is guided by two key principles: (1) diversity: each task uses multiple distinct question templates to capture linguistic variation while preserving clinical rationality; and (2) balance: class distributions are explicitly equalized via prompt sampling to counteract the long-tailed nature of real-world medical data.
Specifically, an LLM-driven pipeline is employed to transform structured disease labels and unstructured radiology reports into multi-tier VQA samples across these four tasks. Ultimately, this pipeline yields a large-scale corpus of 301890 VQA pairs. Detailed prompts, question templates and data distribution are provided in {Supp.~C}.

\noindent\textbf{Reverse CoT Reasoning Corpus:} To construct a hypothesis-driven reverse reasoning corpus, we first define a clinically scoped emergency setting for acute abdominal CT and then build two expert-validated knowledge graphs for this scenario. Following the disease distribution in EmergeCT, we select the 19 most frequent and clinically high-value acute diseases across 8 organs (see Supp.~B), and organize them into an \textit{Organ--Disease Knowledge Graph} (Fig.~\ref{fig:data_curation}(d)) and a \textit{Disease--Sign Knowledge Graph} linking each disease to its prototypical imaging sign descriptors (Supp.~Tab.6). The graphs were initially drafted by a junior radiologist and subsequently reviewed and refined by a senior radiologist based on abdominal CT textbooks, radiology reporting conventions, and expert consensus. We emphasize that this knowledge base is intended as a clinically grounded prototypical prior for reverse reasoning in the emergency setting, rather than an exhaustive disease ontology. We then employ a four-step pipeline to generate logically consistent and clinically grounded reasoning trajectories:
\noindent\textbf{Step 1: Anomaly detection.} To reduce diagnostic complexity and prune the search space, the engine first narrows the candidate disease to abnormal organs. A 3D CNN-based Anomaly Detector is pretrained to compute abnormality scores for each organs ({Supp.~E}) and directly invoked during both data construction and inference. Only diseases associated with flagged abnormal organs are retained for subsequent hypothesis verification.
\noindent\textbf{Step 2: Hypothesis Verification.} For the candidate diseases identified in Step 1, the engine queries the Disease–Sign Knowledge Graph to retrieve their expected imaging signs. These signs are then cross-referenced against ground-truth disease labels and radiology reports to synthesize intermediate reasoning steps.
\noindent\textbf{Step 3: Review.} Constrained to the 19 knowledge graph candidates, Step 2 may overlook alternative diagnoses. To address this, the review step compares the Step 2 candidates with the CT report, identifies missed conditions, including those beyond the predefined set, and constructs corresponding reasoning trajectories as training supervision. CT reports are used solely for data construction and are not required at inference. This enables MORSE to leverage MLLM derived visual representations to recover such diseases, thereby improving the model’s ability to recover conditions beyond the predefined candidate set.
\noindent\textbf{Step 4: Diagnosis Synthesis.} By integrating verification outcomes across all candidate diseases in step 2 and results in step 3, the engine produces a final diagnosis with explicit justification based on sign presence or absence.
This structured pipeline enables the generation of a large-scale reverse chain-of-thought corpus, comprising 49K reasoning trajectories that cover a diverse spectrum of clinical presentations.

\subsection{Multi-stage Diagnostic Capability Injection}
\begin{figure*}[t]
    \centering
    \includegraphics[width=1.0\linewidth]{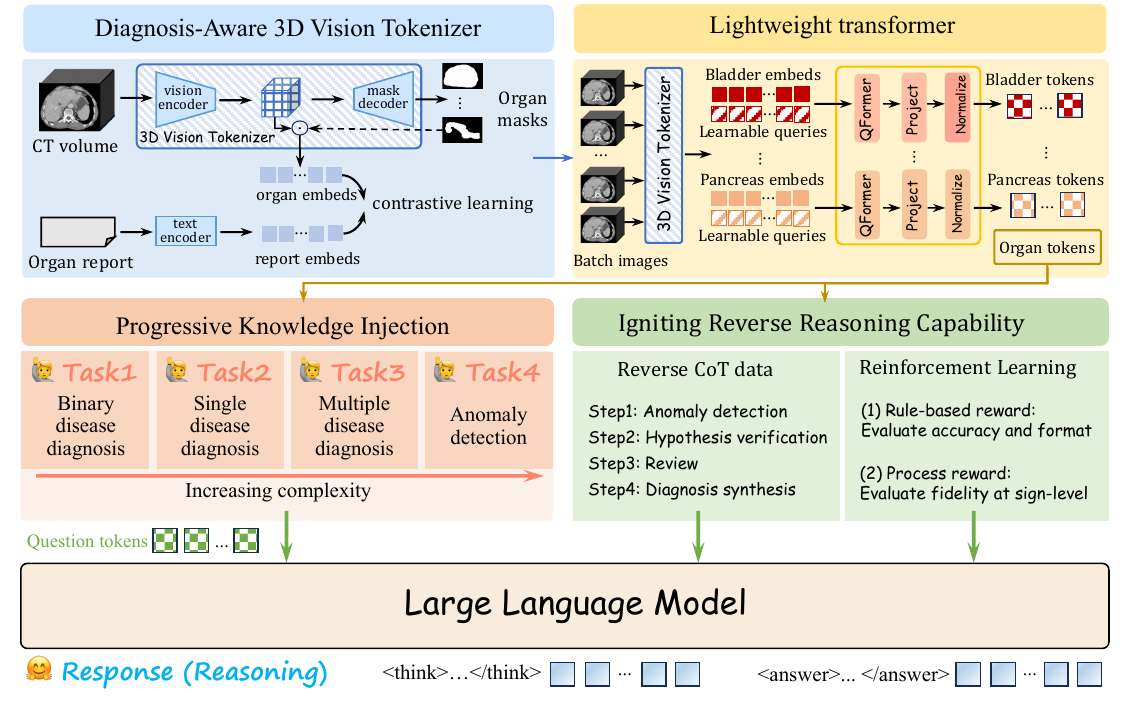}
    \caption{The proposed MORSE architecture. The pipeline begins with a 3D Diagnosis-Aware Vision Tokenizer optimized via contrastive learning for volumetric feature understanding. A lightweight transformer subsequently aligns these visual tokens with the LLM's embedding space. To instill clinical expertise, a four-stage progressive VQA curriculum is employed for stage-wise diagnostic knowledge injection. Finally, the framework ignites the reverse reasoning capability to facilitate explainable and logically consistent disease diagnosis.}
    \label{fig:method}
\end{figure*}

\noindent\textbf{Diagnosis-Aware Vision Tokenizer.}
To enable organ-level reasoning over 3D CT volumes, we design a diagnosis-aware vision tokenizer that produces compact, semantically rich visual tokens for each anatomical region. Unlike prior work that uses off-the-shelf segmentation masks~\cite{shui2025large,cao2025boosting}, our vision tokenizer is trained end-to-end with joint organ-wise contrastive learning and segmentation objectives. We adopt nnUNet~\cite{isensee2021nnu} as the backbone of vision tokenizer due to its strong inductive bias for 3D medical imaging and it could built capability to segment 8 abdominal structures. Furthermore, following established cross-modal paradigms~\cite{shui2025large,cao2025boosting}, a text encoder is employed to project reports into text embeddings for contrastive alignment. The vision tokenizer encodes each organ into visual tokens that capture disease-relevant visual patterns, providing a visual foundation for subsequent language-based reasoning. 

\noindent\textbf{Progressive Knowledge Injection.} Let \( \{\mathbf{z}_{a_i}\}_{i=1}^N \) denote the diagnosis-aware organ tokens generated by our 3D vision tokenizer, where $N=8$ is the total number of organs. We inject this medical visual knowledge into a general LLM via a lightweight transformer \( f_\phi \), trained through supervised fine-tuning (SFT) on four progressive VQA curriculum.

The transformer $f_\phi$ consists of an organ-wise QFormer followed by an MLP projection head. For each organ \( a_i \), it compresses the variable-length token \( \mathbf{z}_{a_i} \) into fixed-length query tokens:
\[
\mathbf{q}_{a_i} = \text{QFormer}(\mathbf{z}_{a_i}; \mathbf{W}_Q), \quad
\mathbf{v}_{a_i} = \text{MLP}(\mathbf{q}_{a_i}),
\]
where \( \mathbf{W}_Q \) are learnable query tokens. The projected tokens \( \{\mathbf{v}_{a_i}\} \) are concatenated with question tokens and fed into the LLM.

We adopt a two-stage SFT strategy aligned with the VQA curriculum. Stage 1: Train only \( f_\phi \) on Tasks 1–2 while keeping other components frozen; Stage 2: Fine-tune the entire pipeline on Task 1–4, enabling gradual acquisition of diagnostic skills.

\subsection{Igniting Reverse Reasoning Capability}
While multi-stage diagnostic injection endows the MLLM with 3D medical understanding, it lacks structured, auditable reasoning, which is essential for clinical trust. To address this, we ignite reverse diagnostic reasoning via a two-phase strategy: cold-start initialization with reverse chain-of-thought data, followed by reinforcement learning with composite rewards.

\noindent\textbf{Cold Start with Reverse CoT Data.} Let \( \mathcal{D}_{\text{CoT}} = \{ (\mathbf{x}, y, \mathbf{r}) \} \) denote the reverse CoT corpus, where \( \mathbf{x} \) is a CT volume, \( y \) is the ground-truth disease, and \( \mathbf{r} = [r_1, \dots, r_T] \) is a step-by-step reasoning trajectory. We conduct cold start via supervised fine-tuning:
\[
\mathcal{L}_{\text{SFT}} = -\mathbb{E}_{(\mathbf{x}, y, \mathbf{r}) \sim \mathcal{D}_{\text{CoT}}} \left[ \log p_\theta(y, \mathbf{r} \mid \mathbf{x}) \right],
\]
where $\theta$ denotes trainable parameters. This stage trains the model to first propose candidate diseases and subsequently verify the associated imaging signs, thereby instantiating a hypothesis-driven reasoning workflow.

\noindent\textbf{Reinforcement Learning with Dual Rewards.} We refine reasoning using Group Relative Policy Optimization (GRPO) with a composite reward:  
\[
R(\mathbf{x}, y, \mathbf{r}) = \lambda_1 R_{\text{rule}}(y) + \lambda_2 R_{\text{process}}(\mathbf{r}).
\]

$\lambda_1$ and $\lambda_2$ are set to 1 by default. Rule-based reward $R_{\text{rule}}$ ensures output format validity and diagnostic correctness:  
  \[
  R_{\text{rule}}(y) = \mathbb{I}[\text{format valid}] + \mathbb{I}[y = y^{\text{pred}}].
  \]

Where $y^{pred}$ is the predicted diagnosis. The process reward evaluates fidelity at the sign-level in thinking process. For each disease-sign pair \( (d,s) \) in \( \mathbf{r} \), let \( {p}_{d,s} \) be the model’s prediction derived from reasoning process and \( p^{\text{gt}}_{d,s} \) the label derived from radiology reports via LLM parsing. Then:  
  \[
  R_{\text{process}}(\mathbf{r}) = \frac{1}{|\mathcal{S}|} \sum_{(d,s) \in \mathcal{S}} \mathbb{I}[{p}_{d,s} = p^{\text{gt}}_{d,s}],
  \]
  which rewards accurate identification of key imaging signs. We emphasize that these sign labels are weak report-derived supervision rather than absolute visual ground truth, following prior works~\cite{fan2025chestx}, and are used only as an auxiliary reward in RL.

The GRPO objective maximizes an advantage-weighted log-likelihood over \textit{K} diverse reasoning trajectories per input:
\[
\mathcal{L}_{\text{GRPO}} = -\mathbb{E}_{\mathbf{x}} \left[ \frac{1}{K} \sum_{k=1}^K \left( R_k - \bar{R} \right) \log \pi_\theta(y, \mathbf{r}_k \mid \mathbf{x}) \right].
\]

where \( R_k = R(\mathbf{x}, y, \mathbf{r}_k) \) is the reward for the \( k \)-th trajectory, \( \bar{R} \) is the average reward across trajectories. This dual-reward framework transforms the MLLM from a passive imitator into an active reasoner that not only diagnoses accurately but also justifies its decisions with clinically grounded evidence.

\begin{table}[t]
\centering
\small
\setlength{\tabcolsep}{0pt}
\begin{tabular*}{\columnwidth}{@{\extracolsep{\fill}}l*{10}{c}@{}}
\toprule
Method & \multicolumn{2}{c}{\makecell{Binary\\disease}}
& \multicolumn{2}{c}{\makecell{Single\\disease}}
& \multicolumn{2}{c}{\makecell{Multiple\\disease}}
& \multicolumn{2}{c}{\makecell{Anomaly\\detection}}
& \multicolumn{2}{c}{Avg.} \\
& E & M & E & M & E & M & E & M & E & M \\
\midrule
\multicolumn{11}{@{}l}{\textit{General MLLMs}} \\
Qwen2.5-VL & 52.6 & 54.9 & 30.7 & 28.5 & 28.6 & 30.8 & 7.61 & 18.4 & 29.9 & 33.2 \\
InternVL3.5 & 57.7 & 59.0 & 33.9 & 35.8 & 25.4 & 28.9 & 11.1 & 20.2 & 32.0 & 36.0 \\
\midrule
\multicolumn{11}{@{}l}{\textit{Medical MLLMs}} \\
LLaVA-Med & 52.0 & 56.2 & 28.2 & 39.2 & 26.5 & 19.0 & 8.92 & 8.28 & 28.9 & 30.7 \\
MedGemma & 57.9 & 51.1 & 45.1 & 20.6 & 37.4 & 34.6 & 12.7 & \textbf{38.1} & 38.3 & 36.1 \\
RadFM & 48.7 & 49.6 & 26.4 & 15.1 & 17.6 & 14.9 & 4.91 & 27.0 & 24.4 & 26.7 \\
M3D & 55.3 & 62.2 & 42.9 & 26.7 & 31.2 & 28.4 & 10.9 & 13.3 & 35.1 & 32.7 \\
M3D-RAD & 56.2 & 51.2 & 36.2 & 19.0 & 27.0 & 27.7 & \underline{18.1} & 22.1 & 34.4 & 30.0 \\
\midrule
\multicolumn{11}{@{}l}{\textit{Reasoning Medical MLLMs}} \\
Med-R1 & 59.3 & 61.9 & 39.0 & 52.2 & 24.9 & 39.6 & 13.8 & 24.9 & 34.3 & 44.7 \\
MedVLM-R1 & 57.3 & 58.9 & 48.5 & 41.3 & 27.0 & 25.6 & 9.37 & 26.8 & 35.5 & 38.2 \\
Hulu-Med & 64.3 & 61.8 & 53.7 & 52.7 & 29.6 & 42.9 & 14.9 & 28.9 & 40.6 & 46.6 \\
Lingshu & \underline{70.6} & \underline{63.5} & \underline{60.0} & \textbf{73.9} & \underline{43.1} & \underline{43.9} & 12.8 & 27.9 & \underline{46.6} & \underline{52.3} \\
\textbf{MORSE} & \textbf{76.9} & \textbf{67.4} & \textbf{86.1} & \underline{72.9} & \textbf{71.6} & \textbf{56.0} & \textbf{49.9} & \underline{31.2} & \textbf{71.1} & \textbf{56.9} \\
\bottomrule
\end{tabular*}
\caption{Results on the Medical VQA benchmark. MORSE is compared with state-of-the-art methods on the EmergeCT (E) and Merlin (M) test sets. Avg: Average.}
\label{tab:vqa_result}
\end{table}

\section{Experiments}

\subsection{Experimental Settings}

\noindent\textbf{Benchmarks.}
We evaluate MORSE on three benchmarks using the test sets of EmergeCT (internal, 5000 patients) and Merlin (external, 5137 patients). (1) Medical VQA benchmark, it assesses foundational medical visual–language understanding through the same four task types used during training. The distribution of these tasks is provided in the {Supp.~C}. (2) Disease diagnosis benchmark, it measures classification performance across 19 acute abdominal diseases using AUC as the primary metric. (3) Reasoning benchmark, it evaluates the clinical validity of generated reasoning paths at patient level and disease level using example-based F1 and disease-based F1 scores on external public Merlin dataset. It verifies whether the reasoning path explicitly mentions imaging signs that are expected for the predicted disease according to medical knowledge and also confirmed in the radiology report.

\noindent\textbf{Baseline Methods.}
We compare MORSE against three categories of baseline methods.
(1) General MLLMs, including Qwen2.5-VL-3B~\cite{bai2025qwen2} (used as our baseline) and InternVL3.5-8B~\cite{chen2024internvl}. Both models process 3D CT images as 2D slices.
(2) Medical MLLMs, including LLaVA-Med~\cite{li2023llava}, MedGemma~\cite{sellergren2025medgemma}, RadFM~\cite{wu2025towards}, M3D~\cite{bai2024m3d}, and M3D-RAD~\cite{gai20253d}. Among these, LLaVA-Med and MedGemma operate on 2D axial slices, whereas RadFM, M3D, and M3D-RAD are designed to process full 3D CT volumes directly.
(3) Medical reasoning MLLMs, including Med-R1~\cite{lai2025med}, MedVLM-R1~\cite{pan2025medvlm}, Lingshu~\cite{xu2025lingshu}, and Hulu-Med~\cite{jiang2025hulu}.

\noindent\textbf{Evaluation metrics and implementation details} are available in Supp.~A.

\begin{table}[t]
\centering
\small
\setlength{\tabcolsep}{0pt}
\begin{tabular*}{\columnwidth}{@{\extracolsep{\fill}}l*{9}{c}@{}}
\toprule
Method
& \makecell[c]{Pan.}
& \makecell[c]{Gall.}
& \makecell[c]{Liver}
& \makecell[c]{Kid.}
& \makecell[c]{Large\\bowel}
& \makecell[c]{Small\\bowel}
& \makecell[c]{Blad.}
& \makecell[c]{Aorta}
& Avg. \\
\midrule
\multicolumn{10}{c}{EmergeCT test set} \\
\midrule
\multicolumn{10}{@{}l}{\textit{General MLLMs}} \\
Qwen2.5-VL
& 50.7 & 52.2 & 51.0 & 53.4 & 50.6 & 51.9 & 50.9 & 52.1 & 51.3 \\
InternVL3.5
& 52.5 & 54.1 & 50.8 & 55.4 & 53.1 & 51.7 & 56.0 & 51.2 & 52.8 \\
\midrule
\multicolumn{10}{@{}l}{\textit{Medical MLLMs}} \\
LLaVA-Med
& 50.7 & 52.1 & 51.3 & 53.1 & 50.9 & 51.6 & 50.7 & 51.0 & 51.3 \\
MedGemma
& 53.3 & 54.8 & 55.9 & 53.4 & 53.5 & 55.0 & 58.2 & 55.2 & 54.5 \\
M3D
& 53.6 & 57.8 & 54.2 & 56.1 & 53.3 & 52.4 & 54.3 & 50.2 & 53.6 \\
RadFM
& 51.3 & 55.2 & 52.6 & 50.8 & 51.8 & 51.3 & 53.4 & 51.0 & 52.1 \\
M3D-RAD
& 51.0 & 52.4 & 53.3 & 54.0 & 55.0 & 56.5 & 57.4 & 58.7 & 54.8 \\
\midrule
\multicolumn{10}{@{}l}{\textit{Reasoning Medical MLLMs}} \\
Med-R1
& 63.7 & 61.9 & 60.1 & 66.7 & 63.2 & 63.5 & 64.1 & 57.0 & 62.4 \\
MedVLM-R1
& 63.1 & 63.0 & 61.8 & 61.0 & 62.9 & 59.4 & 57.2 & 63.1 & 61.9 \\
Hulu-Med
& 65.6 & 67.6 & 68.0 & \underline{69.9} & \underline{67.7} & 63.1 & \underline{70.6} & 55.0 & 65.7 \\
LingShu
& \underline{74.2} & \underline{75.5} & \underline{72.9} & 68.4 & 66.8 & \underline{67.7} & 59.3 & \underline{69.0} & \underline{69.2} \\
\textbf{MORSE}
& \textbf{97.7} & \textbf{87.7} & \textbf{85.2} & \textbf{75.0} & \textbf{80.3} & \textbf{89.9} & \textbf{88.2} & \textbf{85.6} & \textbf{85.6} \\
\midrule
\multicolumn{10}{c}{Merlin test set} \\
\midrule
\multicolumn{10}{@{}l}{\textit{General MLLMs}} \\
Qwen2.5-VL
& 52.1 & 55.8 & 50.5 & 58.2 & 53.1 & 54.7 & 51.9 & 51.7 & 53.3 \\
InternVL3.5
& 56.4 & 53.2 & 58.0 & 50.7 & 55.9 & 54.2 & 51.7 & \underline{58.1} & 55.4 \\
\midrule
\multicolumn{10}{@{}l}{\textit{Medical MLLMs}} \\
LLaVA-Med
& 65.4 & 59.8 & 68.1 & 61.5 & 63.9 & 55.8 & 66.1 & 55.5 & 61.9 \\
MedGemma
& 54.9 & 56.3 & 57.3 & 59.0 & 54.2 & 57.4 & 54.9 & 52.5 & 55.4 \\
M3D
& 51.3 & 50.7 & 51.4 & 52.1 & 50.2 & 53.2 & 52.2 & 50.6 & 51.2 \\
RadFM
& 52.7 & 51.3 & 54.2 & 57.2 & 52.3 & 54.8 & 51.9 & 49.2 & 52.7 \\
M3D-RAD
& 52.2 & 49.6 & 53.7 & 56.7 & 53.5 & 56.3 & 52.7 & 56.8 & 53.9 \\
\midrule
\multicolumn{10}{@{}l}{\textit{Reasoning Medical MLLMs}} \\
Med-R1
& 60.3 & 58.8 & 59.6 & 60.2 & 56.8 & 55.4 & 57.2 & 54.8 & 57.4 \\
MedVLM-R1
& 61.3 & 59.3 & 60.5 & 65.4 & 57.2 & 51.8 & 51.0 & 56.8 & 57.4 \\
Hulu-Med
& 68.4 & 65.3 & 69.4 & \underline{73.5} & \underline{68.5} & \underline{67.9} & 70.9 & 57.9 & \underline{67.4} \\
LingShu
& \underline{72.2} & \underline{69.3} & \underline{77.2} & 70.5 & 62.2 & 65.3 & \underline{72.2} & \textbf{59.6} & 66.8 \\
\textbf{MORSE}
& \textbf{88.5} & \textbf{88.9} & \textbf{87.1} & \textbf{78.0} & \textbf{78.3} & \textbf{89.9} & \textbf{85.1} & 58.0 & \textbf{81.4} \\
\bottomrule
\end{tabular*}

\caption{Results on the Disease Diagnosis benchmark. Detailed AUC scores for each individual disease are provided in Supp. Sec.~F. Pan: Pancreas, Gall: Gallbladder, kid: Kidney, Blad: Bladder.}
\label{tab:disease_auc}
\end{table}

\subsection{Main Results}

\subsubsection{Results on medical VQA benchmark.}
Table 1 presents the performance of various models on the Medical VQA benchmark, evaluated on both the EmergeCT and Merlin test sets. General MLLMs exhibit limited effectiveness in the medical domain. Models specifically fine-tuned on medical data show improvements over general baselines. Among them, medical reasoning MLLMs outperform non-reasoning counterparts. For instance, Lingshu achieves an average accuracy of 46.6\% on EmergeCT, surpassing M3D-RAD by 12.2\%. Our proposed MORSE substantially advances other baselines. It attains an average accuracy of 71.1\% on the internal EmergeCT test set and 56.9\% on the external Merlin test set. Notably, Merlin serves as an external evaluation for all methods. MORSE exceeds the second-best approach Lingshu by 4.6\%.

\subsubsection{Results on disease diagnosis benchmark.}
Accurate disease-level diagnosis is a critical capability for medical MLLMs. To evaluate this, we directly assess MORSE and competing methods on 19 acute abdominal conditions using the AUC as the primary metric. Table 2 reports results on both the EmergeCT and Merlin test sets.
Consistent with findings on the Medical VQA benchmark, medical reasoning MLLMs outperform both general MLLMs and non-reasoning medical variants. However, Lingshu, a strong medical reasoning model, achieves only 69.2\% AUC on EmergeCT and 66.8\% on Merlin, leaving considerable room for improvement.
In contrast, our proposed MORSE achieves 85.6\% AUC on EmergeCT and 81.4\% on Merlin. This represents an absolute improvement of 16.4\% over Lingshu on the EmergeCT and 14.6\% on the Merlin.

\begin{table}[t]
\centering
\small
\setlength{\tabcolsep}{0pt}
\begin{tabular*}{\columnwidth}{@{\extracolsep{\fill}}l*{10}{c}@{}}
\toprule
Model & \makecell[c]{Pat.\\Avg.}
& Pan. & Gall. & Liver & Kid. & \makecell[c]{L.B.}
& \makecell[c]{S.B.}
& Blad. & Aorta & \makecell[c]{Dis.\\Avg.} \\
\midrule
LingShu
& 12.1 & 2.7 & 0.0 & 0.0 & 12.4 & 0.0 & 0.0 & 0.0 & 0.0 & 1.9 \\
\makecell[l]{MedVLM-R1}
& 9.8 & 8.4 & 12.5 & 0.0 & 18.3 & 0.0 & 0.0 & 0.0 & 0.0 & 4.9 \\
Hulu-Med
& 4.6 & 1.3 & 3.6 & 1.1 & 20.0 & 7.3 & 3.7 & 1.2 & 2.3 & 5.1 \\
Med-R1
& 6.7 & 0.5 & 0.0 & \textbf{6.2} & 35.7 & 3.5 & 1.2 & 3.7 & 0.0 & 6.4 \\
\textbf{MORSE}
& \textbf{32.9} & \textbf{32.2} & \textbf{35.4} & 6.1
& \textbf{49.0} & \textbf{17.2} & \textbf{22.6}
& \textbf{17.8} & \textbf{5.1} & \textbf{23.2} \\
\bottomrule
\end{tabular*}
\caption{Reasoning benchmark results on Merlin. We report
patient-level and organ-averaged disease-level F1 scores. L.B.: Large bowel, S.B.: Small bowel.}
\label{tab:reasoning_result}
\end{table}

\subsubsection{Results on reasoning benchmarks.}
While disease identification is essential in clinical practice, reliable diagnosis also requires clinically grounded reasoning that justifies the prediction and rules out alternatives. We therefore evaluate reasoning quality at both the patient and disease levels.
As shown in Table~\ref{tab:reasoning_result}, diagnostic reasoning over 3D CT volumes remains highly challenging for current medical MLLMs. Hulu-Med and Med-R1 achieve only modest patient-level F1 scores of 4.6\% and 6.7\%, and disease-level F1 scores of 5.1\% and 6.4\%, respectively. In contrast, MORSE attains 32.9\% patient-level F1 and 23.2\% disease-level F1, substantially outperforming existing reasoning baselines. These results indicate that hypothesis-driven reverse reasoning improves both reasoning fidelity and diagnostic accuracy.
Supp.~Fig.~1 further illustrates this advantage: Lingshu hallucinates unsupported findings, MedVLM-R1 assigns incorrect imaging signs, whereas MORSE correctly verifies small bowel obstruction while ruling out competing alternatives.

\subsection{Analyses of Data Bias and Review Stage}
A key question is whether MORSE’s gains arise primarily from reverse reasoning rather than from in-domain training alone. To disentangle these factors, we conduct two targeted analyses on EmergeCT, summarized in Table 4. Because many strong baselines are large-scale generalist MLLMs, some already trained on CT datasets comparable to or larger than EmergeCT, fully fine-tuning all of them would be computationally prohibitive. We therefore fine-tune two representative strong baselines, Lingshu and M3D, under the same training data for a controlled comparison. Fine-tuned Lingshu and M3D reach 61.5\% and 47.1\% average VQA accuracy, respectively, while MORSE achieves 71.1\%, showing that the advantage cannot be explained solely by in-domain adaptation. Second, removing the review stage causes a substantial drop from 71.1\% to 67.9\%, confirming that review is a learned and essential component rather than a superficial patch.

\begin{table}[t]
\centering
\small
\setlength{\tabcolsep}{22pt}
\begin{tabular}{lc}
\toprule
Setting & Avg. \\
\midrule
\multicolumn{2}{l}{\textit{Fair comparison with same training data}} \\
\quad Lingshu (fine-tuned) & 61.5 \\
\quad M3D (fine-tuned) & 47.1 \\
\quad MORSE & \textbf{71.1} \\
\midrule
\multicolumn{2}{l}{\textit{Effect of review}} \\
\quad MORSE w/o Review & 67.9 \\
\quad MORSE & \textbf{71.1} \\
\bottomrule
\end{tabular}
\label{tab:targeted_analysis}
\caption{Targeted analyses on fairness and review components on the EmergeCT test set. Avg. denotes average accuracy across the four VQA tasks.}
\end{table}

\begin{table}[t]
\centering
\small
\setlength{\tabcolsep}{3.5pt}
\renewcommand{\arraystretch}{1.0}

\begin{tabular}{
  ccc 
  c   
  cc  
  cc  
  c
}
\toprule
\multicolumn{3}{c}{Vision Tokenizer} & 
\multirow{2}{*}{SFT} & 
\multicolumn{2}{c}{Cold Start} & 
\multicolumn{2}{c}{RL Reward} & 
\multirow{2}{*}{Avg.} \\
\cmidrule(lr){1-3} \cmidrule(lr){5-6} \cmidrule(lr){7-8}
2D & 3D w/o & 3D w/ & & FR & RR & Rule & Process & \\
\midrule
\checkmark & -- & -- & \checkmark & -- & -- & -- & -- & 57.4 \\
-- & \checkmark & -- & \checkmark & -- & -- & -- & -- & 66.8 \\
-- & -- & \checkmark & \checkmark & -- & -- & -- & -- & 70.9 \\
\midrule
-- & -- & \checkmark & \checkmark & \checkmark & -- & -- & -- & 72.0 \\
-- & -- & \checkmark & \checkmark & -- & \checkmark & -- & -- & 75.8 \\
\midrule
-- & -- & \checkmark & \checkmark & -- & -- & \checkmark & -- & 76.8 \\
-- & -- & \checkmark & \checkmark & -- & \checkmark & \checkmark & -- & 78.5 \\
-- & -- & \checkmark & \checkmark & -- & \checkmark & \checkmark & \checkmark & 79.6 \\
\bottomrule
\end{tabular}

\caption{Ablation studies of MORSE on the validation set. 3D w/o (w/) denotes the vision tokenizer without (with) contrastive pretraining. FR and RR denote forward and reverse CoT cold starts, respectively, with identical data, clinical evidence, detector, reports, and KGs. Avg. denotes mean accuracy across four VQA tasks.}
\label{tab:ablation}
\end{table}

\subsection{Ablation Studies}
We conduct comprehensive ablation studies to evaluate the contribution of following components in MORSE: the vision tokenizer design, cold start, and reinforcement learning strategy.

\noindent\textbf{Effectiveness of the Vision Tokenizer and SFT.} We compare three variants of the vision tokenizer: (i) The ViT derived from fine-tuning the pre-trained Qwen-2.5-VL model; (ii) a 3D tokenizer without pretraining; and (iii) our proposed 3D tokenizer with organ-level contrastive pretraining. Although it leverages a strong pretrained ViT backbone, the 2D tokenizer significantly underperforms the 3D variants. This confirms that converting 3D volumes into 2D slices discards critical volumetric cues essential for diagnosing subtle, spatially sparse pathologies. In contrast, the 3D tokenizer with contrastive pretraining attains 70.9\%, outperforming its non-pretrained counterpart, demonstrating that contrastive learning effectively injects disease-aware semantics into the visual representation space.

\noindent\textbf{Effectiveness of Cold Start.} To assess the impact of reasoning-style initialization, we compare SFT alone with cold start training using forward reasoning (FR) and reverse reasoning (RR) CoT data. SFT alone yields 70.9\%, while adding FR improves performance to 72.0\%. Crucially, RR achieves the better performance of 75.8\%, surpassing FR by 3.8\%. This indicates that hypothesis-driven reverse reasoning is more effective than forward chaining in the context of sparse 3D medical signals.

\noindent\textbf{Effectiveness of Reinforcement Learning.} We further investigate the role of reinforcement learning in refining reasoning quality. Starting from the SFT model with an accuracy of 70.9\%, applying rule-based reward alone without cold start initialization improves accuracy to 76.8\%. However, when cold start is combined with rule-based reinforcement learning, accuracy rises to 78.5\%. Most notably, incorporating the process reward further boosts performance to 79.6\%. This confirms that process-level supervision is essential for aligning the model’s intermediate reasoning steps with clinical reality, going beyond mere correctness of the final answer.

\section{Conclusion}
In this work, we present MORSE, a 3D medical multimodal large language model that rethinks diagnostic reasoning through a hypothesis-driven reverse chain-of-thought paradigm. Unlike conventional forward reasoning, where sparse and subtle signs in 3D volumes hinder reliable inference, MORSE begins with candidate diseases, retrieves expected imaging signs from the medical knowledge graph, and actively verifies their presence in the image. This transforms diagnosis into an auditable hypothesis-verification process, yielding both higher accuracy and clinically interpretable justifications.
MORSE achieves state-of-the-art performance across VQA, disease diagnosis, and reasoning benchmarks on both internal EmergeCT and public Merlin datasets.
Our results demonstrate that formulating 3D medical diagnosis as knowledge-guided hypothesis-verification substantially improves diagnostic fidelity while producing traceable, evidence-based reasoning pathways. We believe this paradigm offers a promising direction toward building trustworthy, clinically deployable MLLMs for volumetric medical imaging.

\section*{Acknowledgments}
This work was supported by the Zhejiang Provincial ``Spearhead \& Pathfinder + X'' R\&D Breakthrough Program (Grant No.~2024C03043) and the Zhejiang Province Postdoctoral Research Excellence Funding Program (ZJ2024032).

\bibliography{aaai2027}


\clearpage
\setcounter{topnumber}{3}
\renewcommand{\topfraction}{0.95}
\renewcommand{\floatpagefraction}{0.85}
\renewcommand{\textfraction}{0.05}

\makeatletter
\setlength{\@fptop}{0pt}
\setlength{\@fpsep}{12pt plus 1fil}
\makeatother

\section*{Supplemental Material} 

\subsection{A. Evaluation Metrics and Implementation Details}
\noindent\textbf{Evaluation Metrics.}
For the Medical VQA benchmark, we report accuracy as the primary metric.
For the Disease diagnosis benchmark, we evaluate performance using the AUC. Specifically, for each of the 19 diseases, we prompt the MLLM with a binary diagnostic query and extract the model’s probability for the positive class. This probability serves as the prediction score for AUC computation.
For the Reasoning benchmark, following previous works (Fan et al. 2025; Sun et al. 2025), we use LLM (Qwen-Max) to automatically judge whether the generated reasoning path explicitly mentions disease-relevant imaging signs, and report patient-level and disease-level F1 scores accordingly.

\noindent\textbf{Implementation Details}. 
\textbf{Data preprocessing.} Following prior works, we resample all CT volumes to the spacing of 1 × 1 × 5mm in x, y, and z-axis. Hounsfield Unit (HU) intensities are clipped to the range [-300, 400] and then min–max normalized to [0, 1]. During training, each volume is randomly cropped to a size of 96 × 256 × 384 voxels.
\textbf{Vision tokenizer training.} We train the vision tokenizer using a cosine annealing learning rate schedule. The learning rate is linearly warmed up to 1e-4 over the first epoch and then decayed to 1e-6 over a total of 30 epochs. Training is performed on 16 NVIDIA H20 GPUs with a total batch size of 64.
\textbf{SFT and cold start.} This stage leverages BF16 mixed-precision and gradient accumulation. We optimize trainable parameters with AdamW using a batch size of 16 and a learning rate of 2e-5. Specifically, we train the model for 10 epochs during SFT, while the cold-start phase spans 5 epochs.
\textbf{Reinforcement learning.} We perform reinforcement learning using Group Relative Policy Optimization (GRPO) with a group size of 16 and a total batch size of 256. The KL regularization coefficient is set to 0.01. The composite reward combines rule-based and process rewards with equal weighting. Training is conducted for 1,000 steps using the VerL engine on 16 NVIDIA H20 GPUs.
All reported results are obtained from one training run per method unless otherwise specified. Due to the large-scale 3D training cost, we do not report multi-run averages.

\subsection{B. Disease distribution of EmergeCT and Merlin}
We included 19 diseases through a structured two-stage inclusion process. (1) Expert Curation: Two radiologists identified candidate diseases from real-world emergency scenarios where CT serves as the primary diagnostic modality. (2) Frequency-based Refinement: Diseases were pruned based on their occurrence frequency and clinical significance within the test set, excluding rare or diagnostically ambiguous conditions. Through this systematic approach, we finalized 19 clinically high-value diseases, establishing a solid foundation for evaluating the model's performance in diagnosing acute diseases.
Tables~\ref{sup_tab_dis_emergect_train}, \ref{sup_tab_dis_emergect_val}, and~\ref{sup_tab_dis_emergect_test} summarize the distribution of the 19 emergency diseases across the training, validation, and test sets of EmergeCT, while Table~\ref{sup_tab_dis_merlin_test} presents the corresponding distribution for the Merlin test set.

\begin{table}[t!]
\centering
\caption{Distribution of diseases on EmergeCT train set.}
\label{tab:disease_distribution_train}
\begin{tabular}{lr}
\toprule
\textbf{Disease} & \textbf{Positive Count} \\
\midrule
Pancreatitis & 1590 \\
Pancreatic Duct Stone & 46 \\
Cholecystolithiasis & 3473 \\
Cholecystitis & 2962 \\
Hepatolithiasis & 567 \\
Cholangitis & 115 \\
Nephrolithiasis & 3453 \\
Large Bowel Colitis & 251 \\
Large Bowel Obstruction & 660 \\
Large Bowel Diverticulum & 821 \\
Large Bowel Perforation & 234 \\
Large Bowel Intussusception & 81 \\
Large Bowel Appendicitis & 454 \\
Small Bowel Obstruction & 1838 \\
Small Bowel Volvulus & 226 \\
Small Bowel Intussusception & 95 \\
Bladder Stone & 287 \\
Aortic Aneurysm & 116 \\
Aortic Dissection & 104 \\
\midrule
\textbf{Total} & \textbf{17373} \\
\bottomrule
\end{tabular}
\label{sup_tab_dis_emergect_train}
\end{table}

\begin{table}[t!]
\centering
\caption{Distribution of diseases on EmergeCT validation set.}
\label{tab:disease_distribution_val}
\begin{tabular}{lr}
\toprule
\textbf{Disease} & \textbf{Positive Count} \\
\midrule
Pancreatitis & 146 \\
Pancreatic Duct Stone & 3 \\
Cholecystolithiasis & 295 \\
Cholecystitis & 220 \\
Hepatolithiasis & 35 \\
Cholangitis & 9 \\
Nephrolithiasis & 262 \\
Large Bowel Colitis & 19 \\
Large Bowel Obstruction & 47 \\
Large Bowel Diverticulum & 86 \\
Large Bowel Perforation & 24 \\
Large Bowel Intussusception & 4 \\
Large Bowel Appendicitis & 39 \\
Small Bowel Obstruction & 143 \\
Small Bowel Volvulus & 22 \\
Small Bowel Intussusception & 6 \\
Bladder Stone & 31 \\
Aortic Aneurysm & 9 \\
Aortic Dissection & 11 \\
\midrule
\textbf{Total} & \textbf{1411} \\
\bottomrule
\end{tabular}
\label{sup_tab_dis_emergect_val}
\end{table}

\begin{table}[t!]
\centering
\caption{Distribution of diseases on EmergeCT test set.}
\label{tab:disease_distribution_test}
\begin{tabular}{lr}
\toprule
\textbf{Disease} & \textbf{Positive Count} \\
\midrule
Pancreatitis & 340 \\
Pancreatic Duct Stone & 14 \\
Cholecystolithiasis & 793 \\
Cholecystitis & 632 \\
Hepatolithiasis & 124 \\
Cholangitis & 26 \\
Nephrolithiasis & 786 \\
Large Bowel Colitis & 69 \\
Large Bowel Obstruction & 115 \\
Large Bowel Diverticulum & 266 \\
Large Bowel Perforation & 44 \\
Large Bowel Intussusception & 12 \\
Large Bowel Appendicitis & 83 \\
Small Bowel Obstruction & 313 \\
Small Bowel Volvulus & 39 \\
Small Bowel Intussusception & 22 \\
Bladder Stone & 66 \\
Aortic Aneurysm & 20 \\
Aortic Dissection & 10 \\
\midrule
\textbf{Total} & \textbf{3774} \\
\bottomrule
\end{tabular}
\label{sup_tab_dis_emergect_test}
\end{table}

\begin{table}[t!]
\centering
\caption{Distribution of diseases on Merlin test set.}
\label{tab:disease_positive_distribution_merlin}
\begin{tabular}{lr}
\toprule
\textbf{Disease} & \textbf{Positive Count} \\
\midrule
Pancreatitis & 191 \\
Pancreatic Duct Stone & 18 \\
Cholecystolithiasis & 485 \\
Cholecystitis & 85 \\
Hepatolithiasis & 40 \\
Cholangitis & 47 \\
Nephrolithiasis & 570 \\
Large Bowel Colitis & 296 \\
Large Bowel Obstruction & 400 \\
Large Bowel Diverticulum & 1260 \\
Large Bowel Perforation & 131 \\
Large Bowel Intussusception & 10 \\
Large Bowel Appendicitis & 149 \\
Small Bowel Obstruction & 394 \\
Small Bowel Volvulus & 16 \\
Small Bowel Intussusception & 16 \\
Bladder Stone & 36 \\
Aortic Aneurysm & 42 \\
Aortic Dissection & 9 \\
\midrule
\textbf{Total} & \textbf{4195} \\
\bottomrule
\end{tabular}
\label{sup_tab_dis_merlin_test}
\end{table}

\subsection{C. Details of VQA tasks on EmergeCT and Merlin}
To enhance linguistic diversity while maintaining clinical relevance, we designed ten distinct question templates for each of the four VQA tasks.

\begin{itemize}[leftmargin=1.2em,itemsep=0.4em,topsep=0.2em]
\item \textbf{Question templates of VQA Task1}
\begin{lstlisting}[style=prompt]
Questions = [
    "Is {disease} present?",
    "Are the image signs suggestive of {disease}?",
    "Is {disease} observed?",
    "Do the image signs indicate the presence of {disease}?",
    "Are the signs consistent with the image of {disease}?",
    "Is there image evidence of {disease}?",
    "Are signs associated with {disease} observed?",
    "Are signs associated with {disease} visualized on CT image?",
    "Can {disease} be identified from the image data?",
    "Is {disease} visible on the image?"
]
\end{lstlisting}

\item \textbf{Question templates of VQA Task2}
\begin{lstlisting}[style=prompt]
Questions = [
    "Based on the CT image, which of the following diseases is the most likely diagnosis?",
    "Given the provided CT images, which disease is the most probable?",
    "Based on the image signs, which option best aligns with the patient's current diagnosis?",
    "Based on image analysis, identify the most likely disease affecting the patient.",
    "Which disease is most strongly indicated by the CT images?",
    "Which diagnosis is most supported by the radiological features?",
    "Based on the abnormalities observed in the CT images, select the most likely disease.",
    "What disease does the image suggest is the primary condition?",
    "Which of the following diseases best correlates with the patient's current image presentation?",
    "Based on a comprehensive analysis of image features, which disease is the most probable?"
]
\end{lstlisting}

\item \textbf{Question templates of VQA Task3}
\begin{lstlisting}[style=prompt]
Questions = [
    "Based on the CT image, select all possible diseases the patient may have from the following options (multiple selections allowed).",
    "Given the provided CT images, identify all potential diseases affecting the patient.",
    "Based on the image signs, which of the following diseases might the patient be suffering from?",
    "Based on image analysis, select all disease types that are most likely present in the patient.",
    "Which diseases are indicated by the CT images? (Select all that apply)",
    "What diseases do the radiological features suggest? Please select all applicable options.",
    "Based on the abnormalities observed in the CT images, select all potential diseases.",
    "What diseases does the image suggest the patient may have? Please select all possible options.",
    "Determine which of the following diseases are consistent with the patient's current image presentation.",
    "Based on a comprehensive analysis of image features, which of the following diseases does the patient have? (Multiple selections)"
]
\end{lstlisting}

\item \textbf{Question templates of VQA Task4}
\begin{lstlisting}[style=prompt]
Questions = [
  "Based on the CT image, please list the diseases the patient may have.",
  "According to the provided CT image, identify all diseases the patient may be suffering from.",
  "Based on the image signs, list the most likely disease types for the patient.",
  "What diseases does the CT image suggest the patient may have?",
  "Based on the CT examination results, please indicate all diseases relevant to the patient.",
  "Based on the image presentation, list the diseases consistent with the patient's condition.",
  "Which diseases are suggested by the image features? Please enumerate them in detail.",
  "Based on CT image analysis, which diseases might the patient have? Please list them in detail.",
  "Which diseases best match the patient's current image signs?",
  "Based on the CT image information, analyze the patient's possible diseases.",
]
\end{lstlisting}

We also provide the input prompts utilized for Supervised Fine-Tuning (SFT) and chain-of-thought (CoT) reasoning.
\item \textbf{Input prompt of SFT}
\begin{lstlisting}[style=prompt,breakatwhitespace=false]
<|im_start|>system\nYou are a helpful assistant.\nuser\nThe following is a CT image of the patient:<|image_pad|>\nPlease enclose your answer in <answer></answer> brackets, no additional content is required.\n<|im_end|>\n<|im_start|>assistant
\end{lstlisting}

\item \textbf{Input prompt of chain-of-thought}
\begin{lstlisting}[style=prompt]
<|im_start|>system\nYou are a helpful assistant.\nuser\nThe following is a CT image of the patient:<|image_pad|>\nPlease reason step by step, and enclose your thought process in <think></think> tags. Finally, enclose your answer in <answer></answer> tags as well.\n<|im_end|><|im_start|>assistant
\end{lstlisting}

\end{itemize}

Furthermore, we report a granular distribution of VQA tasks in Table~\ref{sup_tab:vqa_task_distribution_all}, encompassing the exact counts of QA pairs for all four task types across the training, validation, and testing partitions of EmergeCT, as well as the external Merlin test set.

\begin{table}[htbp]
\centering
\scriptsize
\renewcommand{\arraystretch}{1.2} 
\setlength{\tabcolsep}{4pt} 
\caption{Distribution of VQA tasks across EmergeCT and MerlinCT datasets.}
\label{sup_tab:vqa_task_distribution_all}
\begin{tabular}{lrrrr}
\toprule
\textbf{Task Type} & \makecell[b]{\textbf{EmergeCT} \\ \textbf{Train}} & \makecell[b]{\textbf{EmergeCT} \\ \textbf{Validation}} & \makecell[b]{\textbf{EmergeCT} \\ \textbf{Test}} & \makecell[b]{\textbf{Merlin} \\ \textbf{Test}} \\
\midrule
Binary Disease Diagnosis     & 114,164 & 9,556 & 7,498 & 8,390 \\
Single Disease Diagnosis     & 112,472 & 9,344 & 7,570 & 8,360 \\
Multiple Disease Diagnosis   & 40,238  & 3,392 & 2,964 & 3,150 \\
Anomaly Detection & 35,016  & 2,880 & 2,445 & 2,801 \\
\midrule
\textbf{Total}    & \textbf{301,890} & \textbf{25,172} & \textbf{20,477} & \textbf{22,701} \\
\bottomrule
\end{tabular}
\end{table}

\subsection{D. Disease-Sign Knowledge Graph}
For a granular perspective on the knowledge base, we detail the Disease-Sign Knowledge Graph in Table~\ref{sup_tab:organ_disease_signs}, which establishes a rigorous correspondence between 19 acute diseases and their representative CT imaging signs. This tabulated reference highlights the prototypical signs essential for diagnosing each emergency category within our framework.

\begin{table*}[t!]
\centering
\small
\renewcommand{\arraystretch}{1.15}
\caption{We established a disease--sign knowledge graph for the 19 emergency diseases, mapping each condition to its corresponding general CT imaging signs.}
\label{sup_tab:organ_disease_signs}
\begin{tabular}{m{2cm} m{2.5cm} m{10cm}}
\toprule
\textbf{Organ} & \textbf{Disease} & \textbf{Imaging Signs} \\
\midrule

\multirow{2}{*}{Pancreas} 
& Pancreatitis & Blurred peripancreatic fat spaces with patchy low-density shadows and a small amount of exudate. \\
& Pancreatic Duct Stone & Pitted high-density shadows are visible within the pancreas, accompanied by pancreatic duct dilation. \\
\midrule

\multirow{2}{*}{Gallbladder} 
& Cholecystolithiasis & Pitted, round, or nodular high-density stone shadows are visible within the gallbladder cavity. \\
& Cholecystitis & Thickening or roughening of the gallbladder wall, fluid accumulation in the gallbladder, gallbladder enlargement, and blurred or effused spaces in the perigastric fat. \\
\midrule

\multirow{2}{*}{Liver} 
& Hepatolithiasis & Patchy, nodular, or clump-like high-density shadows are visible in the bile ducts, accompanied by bile duct dilation. \\
& Cholangitis & Intrahepatic bile duct dilatation is present, with thickened and irregular bile duct walls. \\
\midrule

Kidney 
& Nephrolithiasis & Punctate or nodular hyperdense foci are seen in the renal pelvis, calyces, or renal parenchyma. \\
\midrule

\multirow{6}{*}{Large Bowel} 
& Colitis & Segmental bowel wall thickening is present, with indistinct pericolic fat planes; edema with peripheral exudation may be present. \\
& Obstruction & Segmental bowel dilatation with intraluminal gas and fluid is present; air--fluid levels are common, and parts of the bowel wall are edematous and thickened. \\
& Diverticulum & Saccular outpouchings are seen in parts of the colonic wall, with focal wall thickening and indistinct peridiverticular fat planes. \\
& Perforation & Free intraperitoneal gas or fluid-attenuation collections are seen in parts of the bowel region, with indistinct fat planes. \\
& Intussusception & The intussuscepted segment shows concentric ring changes or a target sign, with edematous thickening of the bowel wall. \\
& Appendicitis & The appendix is enlarged with wall thickening; increased attenuation of periappendiceal fat with blurring or flocculent exudative changes is present. \\
\midrule

\multirow{3}{*}{Small Bowel} 
& Obstruction & Small-bowel dilatation with intraluminal gas and fluid is present; multiple air--fluid levels are seen, and parts of the small-bowel wall are edematous and thickened. \\
& Volvulus & A whirlpool or spiral sign of the small bowel and mesenteric vessels is present; the bowel proximal to the twisted segment is markedly dilated. \\
& Intussusception & The intussuscepted segment shows concentric ring changes or a target sign, with edematous thickening of the small-bowel wall. \\
\midrule

Bladder 
& Bladder Stone & High-density, well-defined stones can be seen within the bladder cavity, usually single or multiple, and their density is generally higher than that of soft tissue. \\
\midrule

\multirow{2}{*}{Aorta} 
& Aortic Aneurysm & The aorta is significantly dilated locally and is sac-like or fusiform in shape. \\
& Aortic Dissection & A linear low-density shadow within the aortic lumen divides the aorta into true and false lumens. \\
\bottomrule

\end{tabular}
\end{table*}

\subsection{E. Anomaly Detector}
We implement the anomaly detector as a specialized CNN-based classifier for identifying organ-specific abnormalities. The module is built upon our 3D vision tokenizer, which utilizes an encoder-decoder architecture. Specifically, while the encoder captures multi-level visual representations, the decoder generates fine-grained organ masks to extract corresponding organ visual embeddings. Finally, eight independent classification heads are integrated to evaluate the pathological state of each organ based on these extracted embeddings. The classification performance, quantified by AUC scores across the eight organs, is summarized in Table~\ref{sup_tab:anomaly_detector_auc}.

\begin{table}[!t]
\centering
\footnotesize
\renewcommand{\arraystretch}{1.2}
\setlength{\tabcolsep}{25pt}  
\caption{The AUC performance of Anomaly Detector across different organs on EmergeCT test set.}
\label{sup_tab:anomaly_detector_auc}
\begin{tabular}{lc}
\toprule
\textbf{Organ} & \textbf{AUC} \\
\midrule
Pancreas & 95.97 \\
Gallbladder & 89.62 \\
Kidney & 83.94 \\
Large Bowel & 80.60 \\
Small Bowel & 96.31 \\
Bladder & 93.08 \\
Liver & 90.56 \\
Aorta & 92.71 \\
\midrule
\textbf{Mean} & \textbf{90.3} \\
\bottomrule
\end{tabular}
\end{table}

\subsection{F. Detailed AUC for 19 diseases}
In this section, we present the detailed performance evaluation of MORSE across 19 acute diseases on the EmergeCT and Merlin test sets. The specific AUC scores for each disease are summarized in Table~\ref{tab:organ_disease_auc} and Table~\ref{tab:organ_disease_auc_merlin}, respectively.

\begin{table}[t!]
\centering
\caption{The detailed AUC performance for each of 19 diseases on EmergeCT test set.}
\label{tab:organ_disease_auc}
\begin{tabular}{llc}
\toprule
\textbf{Anatomical Organ} & \textbf{Disease} & \textbf{AUC} \\
\midrule
\multirow{2}{*}{Pancreas} 
& Pancreatitis & 96.52 \\
& Pancreatic Duct Stone & 98.93 \\
\midrule
\multirow{2}{*}{Gallbladder} 
& Cholecystolithiasis & 88.54 \\
& Cholecystitis & 86.94 \\
\midrule
\multirow{2}{*}{Liver} 
& Hepatolithiasis & 86.10 \\
& Cholangitis & 84.28 \\
\midrule
Kidney & Nephrolithiasis & 74.99 \\
\midrule
\multirow{6}{*}{Large Bowel} 
& Colitis & 88.73 \\
& Obstruction & 83.78 \\
& Diverticulum & 68.13 \\
& Perforation & 74.26 \\
& Intussusception & 72.91 \\
& Appendicitis & 93.72 \\
\midrule
\multirow{3}{*}{Small Bowel} 
& Obstruction & 94.09 \\
& Volvulus & 88.61 \\
& Intussusception & 86.93 \\
\midrule
Bladder & Bladder Stone & 88.19 \\
\midrule
\multirow{2}{*}{Aorta} 
& Aortic Aneurysm & 90.42 \\
& Aortic Dissection & 80.83 \\
\midrule
\multicolumn{2}{l}{\textbf{Mean}} & \textbf{85.6} \\
\bottomrule
\end{tabular}
\end{table}

\begin{table}[!t]
\centering
\caption{The detailed AUC performance for each of 19 diseases on Merlin test set.}
\label{tab:organ_disease_auc_merlin}
\begin{tabular}{llc}
\toprule
\textbf{Anatomical Organ} & \textbf{Disease} & \textbf{AUC} \\
\midrule
\multirow{2}{*}{Pancreas} 
& Pancreatitis & 82.24 \\
& Pancreatic Duct Stone & 94.74 \\
\midrule
\multirow{2}{*}{Gallbladder} 
& Cholecystolithiasis & 86.39 \\
& Cholecystitis & 91.33 \\
\midrule
\multirow{2}{*}{Liver} 
& Hepatolithiasis & 91.69 \\
& Cholangitis & 82.44 \\
\midrule
Kidney & Nephrolithiasis & 77.99 \\
\midrule
\multirow{6}{*}{Large Bowel} 
& Colitis & 77.49 \\
& Obstruction & 93.74 \\
& Diverticulum & 65.71 \\
& Perforation & 72.85 \\
& Intussusception & 83.45 \\
& Appendicitis & 76.63 \\
\midrule
\multirow{3}{*}{Small Bowel} 
& Obstruction & 94.06 \\
& Volvulus & 94.23 \\
& Intussusception & 81.47 \\
\midrule
Bladder & Bladder Stone & 85.05 \\
\midrule
\multirow{2}{*}{Aorta} 
& Aortic Aneurysm & 63.20 \\
& Aortic Dissection & 52.82 \\
\midrule
\multicolumn{2}{l}{\textbf{Mean}} & \textbf{81.4} \\
\bottomrule
\end{tabular}
\end{table}

\clearpage
\begin{figure*}[p]
    \centering
    \includegraphics[width=1\linewidth]{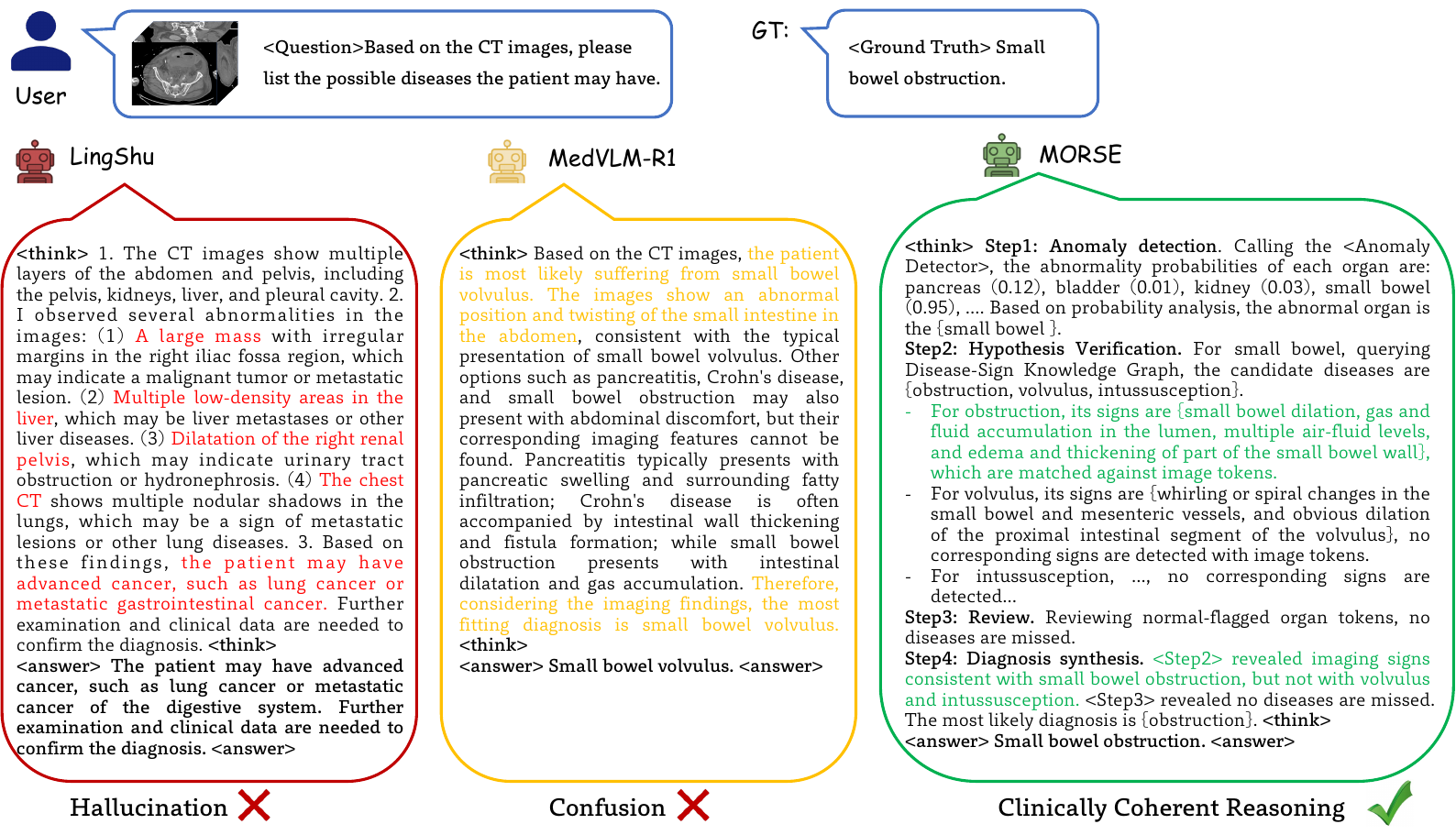}
    \caption{Case study on the Reasoning benchmark. We show the answers and reasoning processes of MORSE and other medical reasoning MLLMs. Red text highlights hallucinated content, while yellow indicates correct identification of an abnormal organ but incorrect attribution of imaging signs or disease. Compared to existing methods, MORSE demonstrates more clinically coherent reasoning.}
    \label{fig:main_result}
\end{figure*}

\end{document}